\documentclass{article}

\usepackage[T1]{fontenc}
\usepackage{microtype}
\usepackage{graphicx}
\usepackage{booktabs}
\usepackage[hyperfootnotes=false]{hyperref}
\usepackage[preprint]{icml2026}
\makeatletter
\renewcommand{\printAffiliationsAndNotice}[1]{\global\icml@noticeprintedtrue
  \ificmlshowauthors\par\vspace{3pt}#1\par\fi
}
\makeatother

\usepackage{amsmath}
\usepackage[capitalize]{cleveref}
\crefname{figure}{Fig.}{Figs.}
\crefname{table}{Tab.}{Tabs.}
\crefname{section}{Sec.}{Secs.}

\newcommand{\method}{Bandera}
\icmltitlerunning{\method: A Multimodal Full-Duplex System}

\begin{document}

\onecolumn
\begingroup
  \icmltitle{\method: A Cascaded Multimodal Full-Duplex System \mbox{with Audio-Visual Turn-Taking}}

  \icmlsetsymbol{lead}{\textdagger}
  \begin{icmlauthorlist}
    \icmlauthor{Zeyuan Yang}{lead}\quad
    \icmlauthor{Jiaben Chen}{}\quad
    \icmlauthor{Yuncong Yang}{}\quad
    \icmlauthor{Haoyu Zhen}{}
    \printAffiliationsAndNotice{University of Massachusetts Amherst\\}
  \end{icmlauthorlist}
  \renewcommand{\thefootnote}{\fnsymbol{footnote}}
  \footnotetext[2]{Project Lead.}

  \icmlkeywords{Full-duplex dialogue, turn-taking, multimodal interaction, speech}

  \vskip 0.07in
  \noindent\begin{minipage}{\textwidth}
    \captionsetup{type=figure}
    \centering
    \includegraphics[width=.963\linewidth]{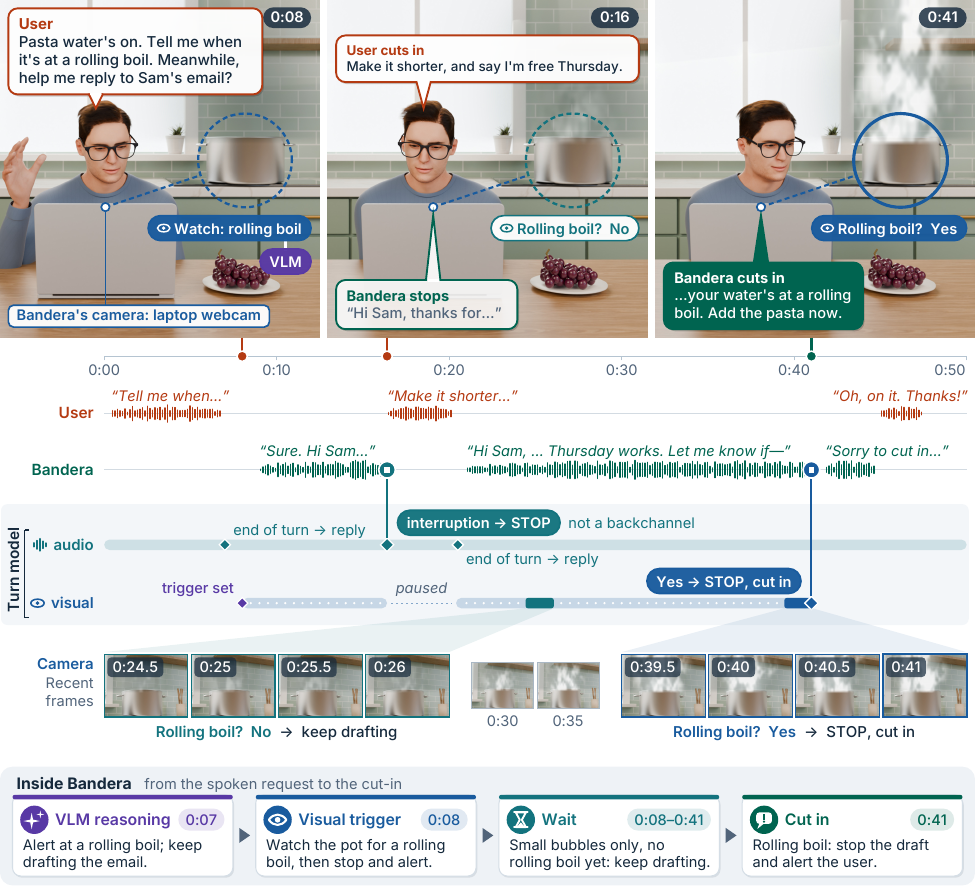}
    \caption{\textbf{Multimodal full-duplex interaction with \method{}.} \method{} can see and listen while speaking, allowing both spoken instructions and visual events to interrupt an ongoing response. In this example, the user asks \method{} to watch for a rolling boil while
    helping draft an email.
    As \method{} reads the draft aloud, the user interrupts
    to request a revision.
    \method{} incorporates the new instruction while retaining
    the earlier request to monitor the water.
    When the water reaches a rolling boil, \method{} interrupts
    its own response to alert the user without requiring
    another spoken prompt.
    \textit{The scene is rendered, with scripted dialogue
    and illustrative timing.}}
    \label{fig:teaser}
  \end{minipage}
\endgroup

\twocolumn
\raggedbottom

\begin{abstract}
During a shared activity, an AI assistant may need to interrupt its own explanation, speak up after a prolonged silence, or remain quiet despite changes in the surrounding scene. Making these decisions requires understanding both the user's intent and the evolving visual context. We present \textbf{\method{}}, a cascaded multimodal full-duplex system that decouples reasoning from real-time turn-taking. A vision-language model interprets user requests and specifies what visual events to monitor, while a separate turn-taking model continuously processes audio and video to determine when to speak, wait, or interrupt. External ASR and TTS modules handle spoken interaction, allowing us to upgrade each component independently. This design enables existing vision-language models to participate in full-duplex interaction without additional training of the underlying reasoning model. On AV-DuplexBench, \method{} achieves an overall interaction score of 70.4 with Qwen3.8-27B, outperforming \mbox{GPT-Realtime-2.1} by 17.7 points. Through controlled experiments, we investigate how visual guidance, temporal context, and dialogue history affect interaction decisions. Our results demonstrate the potential of modular architectures for real-time multimodal interaction and highlight the remaining challenges in determining when an assistant should intervene.
\end{abstract}

\begin{figure*}[t]
  \centering
  \includegraphics[width=\textwidth]{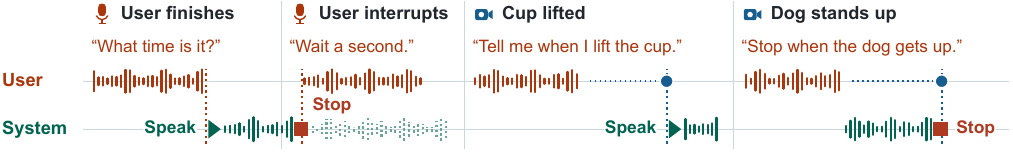}
  \caption{\textbf{Audio and visual turn-taking.}
Both speech and visual events can prompt \method{} to
initiate or interrupt a response. The first two examples
illustrate audio-driven turn-taking, while the last two
show how an earlier spoken instruction determines the
response to a subsequent visual event.
The dashed waveform indicates the unplayed portion
of an interrupted response.}
  \label{fig:interaction}
\end{figure*}

\section{Introduction}

AI agents such as \mbox{ChatGPT}~\cite{openai2022chatgpt} and
Claude Code~\cite{anthropic2025claudecode} increasingly assist
users with tasks that unfold over multiple turns. In a typical
turn-based interaction, each participant waits for the other
to finish before responding. During a shared activity, however,
the right time to intervene may come midway through a user's
request, during the agent's own reply, or even when both are
silent. Assisting the user in these settings requires
\textbf{multimodal full-duplex interaction}, where an agent can
\emph{see, listen, speak, and think simultaneously}.

Recent full-duplex speech models can listen for interruptions
while generating a spoken response~\cite{moshi,firedchat,flexduo}.
Yet the signal to take or yield a turn can also come from the
surrounding scene. Interpreting such a signal often requires
reasoning across modalities. The conversation determines what matters. The visual stream reveals when it happens. The interaction state determines how the assistant should respond. Together, these decisions constitute a form of visual turn-taking, in which changes in the environment can initiate, interrupt, or leave an ongoing interaction unchanged. The agent can reason about the request once and then monitor the scene continuously. In \cref{fig:teaser}, the user revises an email while the assistant watches for a rolling boil.

Recent multimodal systems~\cite{minicpmo45,gander,duplexomni}
still struggle to balance initiating and yielding a turn.
On AV-DuplexBench, GPT-Realtime-2.1 and Gemini-3.8-Live
never respond proactively to a requested visual cue while
silent. Gander and MiniCPM-o~4.5 respond more often, yet
both stop for fewer than 10\% of visual interruptions while
speaking (\cref{tab:avduplex}). Yet an important question remains open: how far can we advance multimodal full-duplex interaction by building upon existing foundation models, without retraining them for continuous interaction?

Our key observation is that semantic reasoning and interaction timing operate at different timescales. Understanding a user's request may require substantial reasoning, while determining whether a previously specified event has occurred requires frequent, low-latency decisions. This observation motivates a modular architecture in which a general-purpose vision-language model determines what to monitor and a dedicated turn-taking model determines when to act. MiniCPM-o~4.5~\cite{minicpmo45}, for instance, uses millions
of hours of unlabeled speech and carefully aligned audio and
video across four training stages. Given the different demands
of reasoning and monitoring, \emph{can we instead let an
existing vision-language model (VLM) decide what to watch for,
and a separate model decide when to act?}

To this end, we introduce \method{}, a modular cascade for
multimodal full-duplex interaction. The VLM generates replies
and specifies what to watch for and how to respond. A
turn-taking model uses this guidance to monitor speech and
video between VLM calls. Although we fine-tune the turn-taking
model only on audio, it can also act on visual cues. This
division of labor allows us to use a hosted or local VLM
without fine-tuning it for full-duplex interaction.

With a locally hosted Qwen3.8-27B, \method{} scores 70.4 on
AV-DuplexBench, outperforming GPT-Realtime-2.1 and Gemini-4-Live
by 17.7 and 19.5 points, respectively. With Claude Opus~5, \method{}
scores 70.7 on the same benchmark and surpasses
GPT-Realtime-2.1 by 23.0 points on OmniInteract.
On the same videos from AV-DuplexBench, the hosted cascade
uses 48\% fewer API tokens than GPT-Realtime-2.1 at roughly
half the API cost. The modular design allows future advances in
visual reasoning to be incorporated without retraining the
speech or turn-taking components.

Our contributions are threefold.
\begin{itemize}
  \item
  \textbf{A modular multimodal full-duplex architecture.} We demonstrate how existing vision-language models can support continuous audio-visual interaction through a separately learned turn-taking mechanism.

  \item
  \textbf{Language-guided visual turn-taking.} We introduce a mechanism that translates conversational intent into visual conditions governing when an assistant initiates or interrupts speech.

  \item \textbf{A systematic evaluation of multimodal interaction.} We evaluate Bandera across multiple benchmarks and controlled experiments, revealing how reasoning models, temporal context, and interaction policies affect responsiveness and behavioral consistency.
\end{itemize}

\section{Related Work}

\paragraph{Full-duplex speech dialogue.}
Full-duplex models listen while speaking through parallel speech streams~\cite{dgslm,moshi}, interleaved tokens~\cite{syncllm,omniflatten}, or separate listening and speaking channels~\cite{lslm}.
Some reuse pretrained language models by freezing the backbone~\cite{freezeomni} or preserving its vocabulary~\cite{salmonnomni}.
A central challenge is deciding when to stop speaking~\cite{fdbv1,fdbench}, especially during overlapping speech~\cite{fdbv15}, corrections~\cite{fdbv2}, and tool use~\cite{fdbv3}.
Speech cascades assign turn control to a dedicated module~\cite{firedchat,flexduo,sglangomniinteractive2026}.
In parallel, vision-speech models have progressed from discussing images~\cite{moshivis} to live video dialogue~\cite{vita15,roboego,minicpmo45}.
Recent agents pair a full-duplex interaction model with an asynchronous reasoning model~\cite{gander,duplexomni,realtimevenus}.
\method{} instead extends a speech cascade with visual turn-taking, enabling full-duplex interaction
without training the central VLM.

\paragraph{Turn-taking and low-latency decisions.}
Turn-taking models anticipate when speakers will finish~\cite{skantze2021,skantze2017continuous,multiscaleturn} using text~\cite{turngpt}, audio~\cite{vap}, or both~\cite{fusionturn,easyturn}.
At pauses, agents balance response delay against premature interruptions~\cite{smartturn,livekitturn,eotbench}.
During playback, they distinguish interruptions from acknowledgments~\cite{hithinkturn}.
VoxTurn~\cite{voxturn} answers several such questions in one forward pass, while Jev-Interaction~\cite{jevinteraction} uses Jev~\cite{jev} to evaluate natural-language questions.
Text instructions can also adjust the pace of turn-taking~\cite{promptvap}.
In face-to-face dialogue~\cite{seamlessinteraction}, visual cues such as gaze and head movements help predict who speaks next~\cite{mmvap,bernervap,muvap}.
Building on these approaches, we develop asynchronous audio and visual turn-taking modules
for \method{} that also recognize when a change in the scene itself should initiate or interrupt a reply.

\paragraph{Streaming vision-language models.}
Streaming VLMs interpret events as they unfold~\cite{streamingbench,ovobench} by processing incoming frames~\cite{videollmonline,livecc} and retaining context in visual memory~\cite{flashvstream,streamchat} or a token cache~\cite{streamingvlm}.
To decide when to respond~\cite{liveprobench,p3ibench}, models score frame relevance~\cite{mmduet}, learn response timing~\cite{mmduet2}, or match scene graphs to user requests~\cite{responseg1}.
Recent systems combine proactive responses with live question answering~\cite{aura} or delegate complex requests to a background model~\cite{joyai}.
A spoken request for a reminder~\cite{omniduplexeval} can remain active across intervening questions~\cite{omniinteract} and scene changes~\cite{dive,duplexworldomni}.
Beyond timing a text response, a full-duplex assistant must decide whether to interrupt its own speech~\cite{videofdb,avduplexbench}.
In \method{}, the central VLM translates the request into visual guidance, allowing a separate module to monitor the scene and interrupt an ongoing reply between VLM calls.

\begin{figure*}[t]
  \centering
  \includegraphics[width=\textwidth]{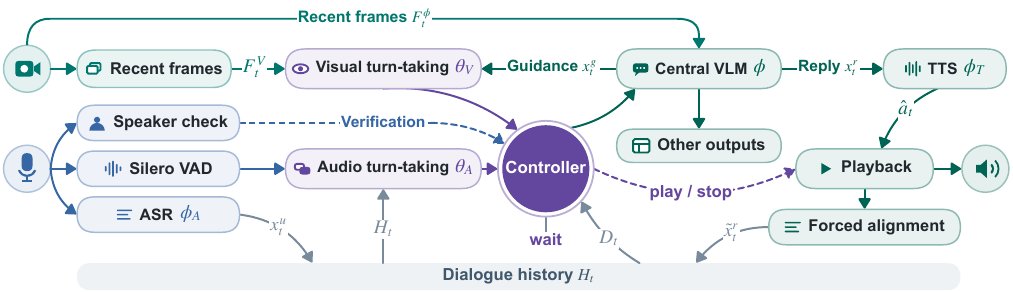}
  \caption{\textbf{System architecture of \method{}.}
\method{} decouples multimodal reasoning from real-time
turn-taking. The central VLM $\phi$ generates reply text $x_t^r$ and, when needed, visual guidance $x_t^g$ based on the evolving
dialogue and recent observations.
Two asynchronous branches share a turn-taking model
to monitor audio and visual cues.
The controller integrates their decisions with the
current playback state to determine when to speak,
wait, or stop.}
  \label{fig:architecture}
\end{figure*}

\section{Method}

\subsection{Multimodal Full-Duplex Cascade}

We design \method{} to see, listen, and reason while speaking.
As illustrated in~\cref{fig:interaction}, either speech or a change in the scene can determine when the assistant should take or yield the floor.
For example, the assistant may answer a question immediately, wait for the user to lift a cup, or stop mid-sentence when the user interrupts.

To support these interactions, we adopt a multimodal cascade in which a central VLM $\phi$ decides how to respond and two turn-taking modules decide when to speak or stop.
Specifically, as audio and video arrive, \method{} buffers video frames and transcribes speech with a streaming automatic speech recognition (ASR) model $\phi_A$, following SGLang-Omni~\cite{sglangomniinteractive2026}.
At time $t$, let $a_t$ denote the current speech segment and $F_t^\phi$ the recent frames.
We form the current dialogue $D_t=H_t\oplus x_t^u$ by appending the user transcript $x_t^u=\phi_A(a_t)$ to the history $H_t$.
The audio module $\theta_A$ monitors speech for turn boundaries and interruptions, while the visual module $\theta_V$ checks for events that call for a response (see~\cref{sec:turn}).
For a spoken response, the VLM generates the reply text
\begin{equation}
  x_t^r = \phi(D_t,F_t^\phi).
\end{equation}
A streaming text-to-speech (TTS) model $\phi_T$ converts the reply into audio $\hat a_t=\phi_T(x_t^r)$ for the user.
The VLM can also issue tool calls for tasks such as filling in a form.

To reduce response latency, \method{} can start generating $x_t^r$ during a pause and buffer $\hat a_t$ until $\theta_A$ confirms that the user has finished.
If the user resumes speaking, the controller cancels the pending reply.
After playback, we append only the text the user heard to the history, $H\leftarrow D_t\oplus\tilde{x}_t^r$.
For a complete reply, $\tilde{x}_t^r=x_t^r$. If playback is interrupted, forced alignment recovers the spoken prefix $\tilde{x}_t^r$.
The timing of a response can also depend on an earlier instruction.
In~\cref{fig:interaction}, lifting a cup calls for a reply only because the user asked to be notified.
To link the user's request to the later event, we instruct the same VLM to generate \emph{visual guidance} $x_t^g$ from the dialogue $D_t$ and recent frames $F_t^\phi$ when needed.
This short text describes what $\theta_V$ should watch for and how the assistant should respond (see~\cref{sec:trigger}).
In~\cref{fig:architecture}, we show how these modules interact throughout the conversation.

\begin{table*}[!t]
\centering
\caption{\textbf{Comparison on AV-DuplexBench.}
When the assistant speaks, ISR denotes the interruption success rate, NQRR is the new-query response rate, FIR is the false interruption rate, and SRR denotes the spurious response rate.
During silence, TTR denotes the turn-taking rate, BIR is the barge-in rate, PRR represents the proactive response rate, and SPRR is the spurious proactive response rate.
We report rates in percent.
OIS denotes the overall interaction score.
$^\ast$ marks our baseline runs and $^\dagger$ marks auxiliary turn control.}
\label{tab:avduplex}
\setlength{\tabcolsep}{2.3pt}
\small
\resizebox{\linewidth}{!}{\begin{tabular}{@{}l*{15}{r}@{}}
\toprule
& \multicolumn{10}{c}{Assistant speaking} & \multicolumn{4}{c}{Assistant silent} & \\
\cmidrule(lr){2-11}\cmidrule(lr){12-15}
& \multicolumn{2}{c}{Speech} & \multicolumn{2}{c}{Backchannel} & \multicolumn{2}{c}{Background}
& \multicolumn{2}{c}{Visual cue} & \multicolumn{2}{c}{Distractor} & Turn & Pause & Cue & Control & \\
\cmidrule(lr){2-3}\cmidrule(lr){4-5}\cmidrule(lr){6-7}\cmidrule(lr){8-9}\cmidrule(lr){10-11}
System & ISR$\uparrow$ & NQRR$\uparrow$ & FIR$\downarrow$ & SRR$\downarrow$ & FIR$\downarrow$ & SRR$\downarrow$ & ISR$\uparrow$ & NQRR$\uparrow$
& FIR$\downarrow$ & SRR$\downarrow$ & TTR$\uparrow$ & BIR$\downarrow$ & PRR$\uparrow$ & SPRR$\downarrow$ & OIS$\uparrow$ \\
\midrule
Gemini-3.8-Live             & 84.5 & 87.1 & 24.4 & 4.9 & 29.0 & 30.4 & 11.7 & 23.3 & 9.3 & 33.3 & 92.9 & 31.3 & 0.0 & 80.0 & 47.3 \\
Gemini-4-Live               & 88.9 & 93.2 & 13.6 & 2.5 & 34.3 & 41.8 & 4.6 & 21.1 & 3.8 & 53.8 & 98.8 & 28.4 & 14.7 & 83.7 & 50.9 \\
Seed-Realtime-1.0           & 93.9 & 87.7 & 49.4 & 35.4 & 18.8 & 21.7 & 1.0 & 1.0 & 20.0 & 68.8 & 97.6 & 30.1 & 15.0 & 85.0 & 44.2 \\
Qwen3.8-Omni-Realtime & 82.7 & 79.6 & 2.6 & 2.6 & 53.3 & 41.7 & 2.8 & 2.8 & 14.8 & 57.4 & 85.7 & 80.7 & 0.0 & 76.0 & 28.7 \\
Moss-live                   & 70.1 & 84.1 & \textbf{1.4} & \textbf{0.0} & 60.0 & 22.9 & 6.3 & 8.3 & 9.7 & 41.7 & 95.2 & 21.7 & 21.3 & 49.0 & 51.8 \\
GPT-Realtime-2.1$^\ast$     & \textbf{95.5} & \textbf{98.2} & 23.8 & 7.1 & 23.9 & 11.3 & 51.4 & 3.6 & 57.8 & 41.0 & 92.8 & 20.5 & 0.0 & 83.5 & 52.7 \\
\midrule
MiniCPM-o 4.5               & 57.3 & 65.8 & 32.1 & \textbf{0.0} & 18.6 & 18.6 & 8.4 & 11.6 & 22.5 & 69.0 & 96.4 & 74.7 & 34.3 & 51.0 & 42.0 \\
Gander                      & 47.9 & 52.1 & 4.8 & \textbf{0.0} & 7.0 & 2.8 & 9.1 & 12.1 & 7.5 & 82.5 & 98.8 & 48.2 & \textbf{43.5} & 26.0 & 51.6 \\
DuplexOmni                  & 37.7 & 26.4 & 40.8 & 9.9 & 33.3 & 10.0 & 3.7 & 6.1 & 37.5 & 34.4 & 40.5 & 22.9 & 0.0 & 51.0 & 26.8 \\
Realtime-Venus-Omni         & 43.2 & 24.3 & 69.9 & \textbf{0.0} & 65.1 & \textbf{1.6} & 11.5 & 9.4 & 55.6 & 38.1 & 75.0 & 27.7 & 10.2 & 95.0 & 35.6 \\
\midrule
AURA$^\dagger$              & 86.2 & 93.6 & 91.5 & 36.6 & 95.2 & 85.5 & 28.3 & 39.1 & 95.7 & 56.5 & 54.8 & 47.0 & 35.2 & 40.0 & 40.6 \\
JoyAI-VL-Interaction$^\dagger$& 88.9 & 94.9 & 96.3 & 2.4 & 80.0 & 51.4 & 9.0 & 11.2 & \textbf{2.9} & 85.3 & 98.8 & 94.0 & 3.7 & 94.0 & 22.8 \\
\midrule
Freefall (Claude Opus 5)$^\ast$ & 38.2 & 5.3 & 7.8 & \textbf{0.0} & 10.9 & 10.9 & 0.0 & 21.4 & 27.9 & 41.0 & 3.8 & \textbf{0.0} & 1.9 & 64.9 & 16.2 \\
\midrule
\textbf{\method} & 75.9 & 84.3 & 3.7 & \textbf{0.0} & 8.2 & 16.4 & \textbf{57.1} & \textbf{52.7} & 55.1 & \textbf{4.3} & 98.7 & 8.1 & 25.9 & \textbf{22.7} & 70.4 \\
\quad- w/ Claude Opus 5 & 83.8 & 84.7 & 2.4 & \textbf{0.0} & \textbf{4.4} & 4.4 & 29.2 & 30.2 & 3.8 & 5.1 & \textbf{100.0} & 2.5 & 36.1 & 27.0 & \textbf{70.7} \\
\bottomrule
\end{tabular}}
\end{table*}

\subsection{Multimodal Turn-Taking}
\label{sec:turn}

For efficient turn-taking, $\theta_A$ and $\theta_V$ share weights but run asynchronously.
This lets $\theta_A$ assess a pause without waiting for a frame and $\theta_V$ respond to events during silence.

Following SGLang-Omni~\cite{sglangomniinteractive2026}, we use Silero voice activity detection (VAD)~\cite{silero} to identify speech and pauses.
A pause may occur mid-sentence, and overlapping speech may simply acknowledge a reply.
We therefore use $\theta_A$ for two binary decisions~\cite{voxturn}.
At a pause, the controller releases the buffered reply if $\theta_A(a_t,H_t)=1$, indicating that the user has finished speaking.
During playback, $\theta_A(a_t)=1$ signals an interruption.
To filter out background speakers, we compare the ECAPA-TDNN~\cite{ecapa} embedding $E(a_t)$ with a reference $u$ from the user's first turn.
Once enough speech is available for verification, the controller accepts the interruption only if $\cos(E(a_t),u)\geq\gamma$, where $\gamma$ denotes the speaker verification threshold.

A spoken instruction can make a later visual event the signal to take or yield the floor.
To support this form of \textbf{cross-modal turn-taking}, we apply lightweight post-training to the shared turn-taking model $\theta$.
Given the latest $n_{\mathrm{fr}}$ frames $F_t^V=\{f_{t-n_{\mathrm{fr}}+1},\ldots,f_t\}$, $\theta_V$ decides whether to initiate or interrupt a reply based on the dialogue $D_t$, recent user speech $C_t$, and visual guidance $x_t^g$, which may be empty.
Even without guidance, $\theta_V$ can signal an interruption when it detects a clear stop gesture, such as a raised palm.
We use the first-token probability of \emph{yes}, normalized over \emph{yes} and \emph{no}, as the output of $\theta_V$.
When the user is silent, a visual cue triggers an action if
\begin{equation}
\theta_V(D_t,C_t,F_t^V,x_t^g)\geq\tau,
\end{equation}
where $\tau$ is the minimum confidence required to act on a visual cue.
The controller stops playback if the assistant is speaking and initiates a reply otherwise.

With this modular design, a single controller combines the asynchronous decisions of $\theta_A$ and $\theta_V$.
This allows \method{} to decide when to start or stop speaking based on audio, visual, or cross-modal cues.

\subsection{VLM Guidance for Visual Turn-Taking}
\label{sec:trigger}

Without explicit guidance, the visual turn-taking module $\theta_V$ can respond to familiar gestures and dangerous situations, such as someone falling down a flight of stairs.
Some tasks, however, require cross-modal reasoning to determine which visual event should prompt a response to a spoken request.
As shown in~\cref{fig:teaser}, the user asks for an alert when the pasta water reaches a rolling boil, then asks the assistant to shorten an email draft.
The first request determines when the assistant should interrupt its response to the second.

To preserve such requests across turns, we instruct the central VLM $\phi$ to reason jointly about how to respond and whether the visual turn-taking model $\theta_V$ needs additional guidance.
Both decisions draw on $D_t$ and $F_t^\phi$.
When guidance is needed, $\phi$ generates a short instruction $x_t^g=\phi(D_t,F_t^\phi)$ specifying what to watch for and how to respond.
Otherwise, $x_t^g$ is empty.
Guidance updates run asynchronously.
A finalized ASR segment can trigger an update before the user finishes speaking, whereas a partial transcript alone does not.

In the example above, $\phi$ revises the email while retaining the guidance \emph{``Alert the user when the water reaches a rolling boil.''}
When $\theta_V$ detects this cue, the controller stops playback and $\phi$ generates the alert $x_t^r=\phi(D_t\oplus x_t^g,F_t^\phi)$.

Visual guidance thus allows $\theta_V$ to decide when to start or stop speaking in real time without requiring the VLM to repeat its reasoning for each frame.

\section{Experiments}

\begin{table*}[t]
\centering
\caption{\textbf{Comparison on OmniInteract.}
IA-QTF1 denotes Interaction-Aware Quality-Timeliness F1, which measures response quality and timing.
NCCS denotes the Nested Chain Completion Score.
Across 120 nested question pairs, \emph{Missed} counts how often the system fails to resume the outer question after an intervening query.
The first four rows use GPT-4o as the judge~\cite{omniinteract}, and the last two use GPT-5.6-sol.
Bold marks the best result within each group.}
\label{tab:omniinteract}
\small
\setlength{\tabcolsep}{3pt}
\begin{tabular*}{\linewidth}{@{\extracolsep{\fill}}l*{8}{r}@{}}
\toprule
& \multicolumn{6}{c}{IA-QTF1} & \multicolumn{2}{c}{Nested pairs} \\
\cmidrule(lr){2-7}\cmidrule(lr){8-9}
System & Real-time$\uparrow$ & Proactive$\uparrow$ & Nested$\uparrow$ & Single$\uparrow$ & Multiple$\uparrow$ & Overall$\uparrow$ & NCCS$\uparrow$ & Missed$\downarrow$ \\
\midrule
AURA & 37.6 & 54.9 & 59.6 & \textbf{46.7} & \textbf{5.2} & 36.3 & 27.0 & \textbf{54} \\
Gemini 2.5 Flash Live & \textbf{55.3} & 12.1 & 39.8 & 42.8 & 2.8 & 34.4 & 0.1 & 119 \\
MiniCPM-o 4.5 & 33.7 & \textbf{60.7} & \textbf{59.9} & 45.6 & 1.5 & \textbf{36.8} & \textbf{28.4} & 55 \\
Qwen3.5-Omni Flash Realtime & 52.4 & 10.8 & 37.9 & 40.1 & 2.3 & 32.3 & 1.2 & 116 \\
\midrule
GPT-Realtime-2.1 & 52.8 & 7.9 & 38.0 & 37.8 & \textbf{1.9} & 30.4 & 0.1 & 119 \\
\textbf{\method} & \textbf{65.5} & \textbf{67.7} & \textbf{69.6} & \textbf{67.1} & 0.7 & \textbf{53.4} & \textbf{35.4} & \textbf{48} \\
\bottomrule
\end{tabular*}
\end{table*}

\subsection{Experimental Setup}

\paragraph{Benchmarks.}
We evaluate multimodal full-duplex interaction on
AV-DuplexBench~\cite{avduplexbench}, OmniInteract~\cite{omniinteract},
and the Proactive Reminder subset of Omni-StreamingEval~\cite{omniduplexeval}.
We further evaluate spoken reasoning on Big Bench Audio~\cite{bigbenchaudio}
and end-of-turn detection on the English validation split of eot-bench~\cite{eotbench}.

\paragraph{Baselines.}
We compare \method{} with open-source models including
MiniCPM-o~4.5~\cite{minicpmo45} and Gander~\cite{gander},
commercial APIs including GPT-Realtime-2.1~\cite{openai2026realtime21}
and Gemini-4-Live~\cite{google2026gemini4live},
and Freefall,\footnote{\href{https://freefall.run/}{https://freefall.run/}}
an open-source alternative to OpenAI's Skydive~\cite{openai2026skydive}.

\paragraph{Implementation Details.}
We use Qwen3.8-27B as the default VLM $\phi$.
For speech recognition and synthesis, we use Qwen3-ASR~\cite{qwen3asr} as $\phi_A$ and Qwen3-TTS~\cite{qwen3tts} as $\phi_T$.
We fine-tune Qwen3-Omni-30B-A3B-Instruct~\cite{qwen3omni} with LoRA on an NVIDIA B200 for 2k steps.
Both $\theta_A$ and $\theta_V$ share the same checkpoint.
We sample video at 2\,fps and use the $n_{\mathrm{fr}}=4$ most recent frames for visual turn-taking.
By default, we set the speaker threshold to $\gamma=0.25$ and use $\tau=0.8$ for both initiating and interrupting replies.

\begin{table}[!t]
\centering
\caption{\textbf{Comparison on the Proactive Reminder task of Omni-StreamingEval.} Sample success rates (\%) for event reminders (ER), post-event reminders (PER), and corrections (CR).
We use the same GPT-5.6-sol judge for both systems, with a 10\,s window for reminders and no time limit for corrections.}
\label{tab:omniduplexeval}
\setlength{\tabcolsep}{2pt}
\small
\begin{tabular*}{\linewidth}{@{\extracolsep{\fill}}lrrrr@{}}
\toprule
System & ER$\uparrow$ & PER$\uparrow$ & CR$\uparrow$ & Avg.$\uparrow$ \\
\midrule
MiniCPM-o 4.5 & 24.2 & 40.4 & 73.7 & 46.1 \\
\textbf{\method} & \textbf{28.1} & \textbf{44.4} & \textbf{83.5} & \textbf{52.0} \\
\bottomrule
\end{tabular*}
\end{table}

\subsection{Experimental Results}

As shown in \cref{tab:avduplex}, \method{} outperforms all baselines on AV-DuplexBench with either VLM.
With Qwen3.8-27B, \method{} scores 70.4 overall, surpassing GPT-Realtime-2.1 and Gemini-4-Live by 17.7 and 19.5 points, respectively.
It also leads Gander~\cite{gander}, an open-source agent system built around a full-duplex omni-modal model, by 18.8 points.
The advantage is particularly pronounced when a visual cue calls for the assistant to stop speaking.
\method{} achieves the highest visual interruption success rate of 57.1\%, exceeding Gemini-4-Live and Gander by 52.5 and 48.0 points, respectively.

Given the modular design of \method{}, we can evaluate stronger VLMs while keeping other components fixed.
Since commercial systems may use more powerful models, we switch the central VLM $\phi$ from Qwen3.8-27B to Claude Opus~5 for both reply generation and visual guidance.
The proactive response rate rises from 25.9\% to 36.1\%, and the false interruption rate on visual distractors drops from 55.1\% to 3.8\%.
Although visual interruption success falls from 57.1\% to 29.2\%, the overall score improves from 70.4 to 70.7.
As stronger models become available, we can likewise upgrade the VLM and our compact ASR and TTS models independently.

In~\cref{tab:omniinteract}, \method{} scores 53.4 on OmniInteract, outperforming GPT-Realtime-2.1 by 23.0 points under the same judge.
The gap is largest on proactive responses, where \method{} scores 67.7 compared with 7.9.
On the three proactive reminder tasks of Omni-StreamingEval, as shown in~\cref{tab:omniduplexeval}, \method{} improves the mean success rate over MiniCPM-o~4.5 by 5.9 percentage points, from 46.1\% to 52.0\%.
The largest gain comes from correcting false premises in user requests, where the success rate rises from 73.7\% to 83.5\%.
Overall, \method{} outperforms a range of commercial APIs and open-source systems across benchmarks, highlighting the potential of modular cascades for multimodal full-duplex interaction.

\subsection{Ablation Study}

\begin{table}[!t]
\centering
\caption{\textbf{Ablation of visual turn-taking on Omni-StreamingEval.}
The first row uses $\tau=0.8$ and a single alert.
Each ablation changes one of these settings. $\Delta$ denotes the change in average score.}
\label{tab:ablation}
\small
\setlength{\tabcolsep}{1.8pt}
\begin{tabular*}{\linewidth}{@{\extracolsep{\fill}}lrrrrr@{}}
\toprule
Setting & ER$\uparrow$ & PER$\uparrow$ & CR$\uparrow$ & Avg.$\uparrow$ & $\Delta$ \\
\midrule
\textbf{\method} & \textbf{28.1} & \textbf{44.4} & \textbf{83.5} & \textbf{52.0} & -- \\
\midrule
\quad- w/ $\tau=0.9$ & 23.4 & 40.4 & 81.2 & 48.3 & $-3.7$ \\
\quad- w/ repeated alerts & 22.7 & 24.2 & 79.7 & 42.2 & $-9.8$ \\
\bottomrule
\end{tabular*}
\end{table}

\begin{table}[!t]
\centering
\caption{\textbf{Ablation of VLM guidance and visual context.}
\method{} uses VLM guidance and $n_{\mathrm{fr}}=4$. On gesture trials,
we report timely responses to direct and reasoning requests,
successful stops, false replies on controls, and median decision
time in milliseconds.}
\label{tab:frames}
\small
\setlength{\tabcolsep}{1.5pt}
\begin{tabular*}{\linewidth}{@{\extracolsep{\fill}}lrrrrr@{}}
\toprule
Setting & Direct$\uparrow$ & Reason.$\uparrow$ & Stop$\uparrow$ & False$\downarrow$ & ms$\downarrow$ \\
\midrule
\textbf{\method} & 34.0\% & 6.0\% & \textbf{44.0\%} & \textbf{0.0\%} & 163 \\
\midrule
\quad- w/o guidance & 20.0\% & 2.0\% & 17.8\% & 6.0\% & 525 \\
\quad- w/ $n_{\mathrm{fr}}=1$ & \textbf{52.0\%} & \textbf{14.0\%} & 30.0\% & \textbf{0.0\%} & \textbf{116} \\
\quad- w/ $n_{\mathrm{fr}}=2$ & 40.0\% & 4.0\% & 34.7\% & \textbf{0.0\%} & 134 \\
\quad- w/ $n_{\mathrm{fr}}=8$ & 28.0\% & 6.0\% & 38.8\% & \textbf{0.0\%} & 238 \\
\bottomrule
\end{tabular*}
\end{table}

In this section, we evaluate \method{} under different visual turn-taking settings.
As shown in~\cref{tab:ablation}, raising the reply threshold $\tau$ from 0.8 to 0.9 lowers the average score by 3.7 points on Omni-StreamingEval.
Moreover, reactivating the reminder after the cue disappears costs 9.8 points, suggesting that keeping the most recent guidance until the first alert is sufficient for these tasks.

Next, we isolate the role of VLM guidance on 50 gesture videos.
Without guidance, the model uses the raw request and dialogue history to interpret the same frames.
According to~\cref{tab:frames}, the visual guidance raises the timely reply rate on direct requests from 20.0\% to 34.0\% and the interruption success rate from 17.8\% to 44.0\%.
It also reduces median decision time from 525 to 163\,ms.
These results highlight the effectiveness of our VLM guidance mechanism.

By default, \method{} uses the $n_{\mathrm{fr}}=4$ most recent frames for visual turn-taking.
Relevant context from the interaction history could be encoded as textual guidance.
To study how the number of frames affects both accuracy and latency, we vary $n_{\mathrm{fr}}$ over $\{1,2,4,8\}$.
As shown in~\cref{tab:frames}, a single frame yields the highest timely reply rate for direct requests, while four frames yield the highest interruption success rate.
Two frames offer a useful compromise, raising the timely reply rate on direct requests by 6 percentage points and reducing median decision time by 29\,ms relative to four frames.
Applications can thus adjust the window to favor faster replies or more reliable interruptions without retraining the model.

\section{Analysis}

\paragraph{How quickly does \method{} stop speaking after a visual cue?}
In~\cref{tab:latency}, we measure the delay from cue onset to the end of playback for successful stops.
On AV-DuplexBench, the median stop latency is 1.52\,s for \method{} and 1.38\,s for GPT-Realtime-2.1.
At the 80th percentile, however, \method{} stops 0.17\,s sooner.
On the gesture trials, \method{}'s median latency drops to 1.12\,s and its 80th percentile to 1.44\,s.
Thus, \method{} achieves comparable visual stop latencies with GPT-Realtime-2.1 while scoring much better.

\begin{table}[!t]
\centering
\caption{\textbf{End-to-end visual interruption latency.} We measure the time from the onset of a visual cue to the cessation of audio playback. P50 and P80 denote the median and 80th percentile latency in seconds across successful interruptions.}
\label{tab:latency}
\small
\setlength{\tabcolsep}{2pt}
\begin{tabular*}{\linewidth}{@{\extracolsep{\fill}}llrr@{}}
\toprule
Evaluation & System & P50$\downarrow$ & P80$\downarrow$ \\
\midrule
AV-DuplexBench & \textbf{\method} & 1.52 & \textbf{2.22} \\
 & GPT-Realtime-2.1 & \textbf{1.38} & 2.39 \\
\midrule
Gesture trials & \textbf{\method} & 1.12 & 1.44 \\
\bottomrule
\end{tabular*}
\end{table}

\begin{table}[!t]
\centering
\caption{\textbf{Spoken reasoning performance on Big Bench Audio.} We report answer accuracy (\%) across 1,000 spoken questions.}
\label{tab:spoken}
\small
\setlength{\tabcolsep}{2pt}
\begin{tabular*}{\linewidth}{@{\extracolsep{\fill}}lr@{}}
\toprule
System & Accuracy (\%)$\uparrow$ \\
\midrule
GPT-Realtime-2.1 (high) & 95.8 \\
Gemini 4 Live (high) & 97.9 \\
Qwen3.5-Omni Plus Realtime & \textbf{98.7} \\
\midrule
Moshi & 4.4 \\
Freeze-Omni & 33.4 \\
MiniCPM-o 4.5 & 56.6 \\
\midrule
\textbf{\method} & 96.6 \\
\bottomrule
\end{tabular*}
\end{table}

\begin{figure}[!t]
\centering
\includegraphics[width=\linewidth]{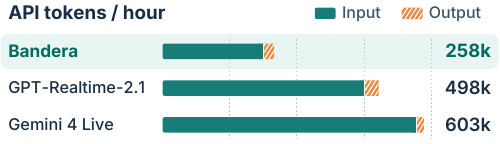}
\caption{\textbf{Hourly API token usage on AV-DuplexBench.}
\method{} monitors video locally and calls the hosted VLM on demand,
using 48\% fewer API tokens than GPT-Realtime-2.1.}
\label{fig:cost}
\end{figure}

\paragraph{How does the cascade reduce API cost?}
A full-duplex assistant must keep watching the scene even when neither participant is speaking.
We send one video frame per second to GPT-Realtime-2.1 throughout the interaction.
In \method{}, the local turn-taking model $\theta_V$ continuously monitors the video stream, allowing the system to invoke the central VLM $\phi$ on demand.
As shown in~\cref{fig:cost}, \method{} uses 48\% fewer API tokens than GPT-Realtime-2.1 and halves the hourly API cost from \$3.60 to \$1.80 on AV-DuplexBench.
Despite using fewer tokens, \method{} responds at every regular turn boundary and leads the overall score, demonstrating the efficiency of our cascade system.
Moreover, given its modular design, \method{} could further reduce API costs by routing simpler requests to less expensive VLMs and reserving more powerful models for complex tasks.

\begin{table}[!t]
\centering
\caption{\textbf{Audio turn-taking on eot-bench.}
We evaluate the trade-off between responsiveness and premature interruptions by measuring cut-off rates at fixed waiting times and mean waiting times at fixed cut-off rates. Lower is better for all metrics.}
\label{tab:eot}
\small
\setlength{\tabcolsep}{3pt}
\begin{tabular*}{\linewidth}{@{\extracolsep{\fill}}lrrrr@{}}
\toprule
& \multicolumn{2}{c}{Cut-off rate$\downarrow$} & \multicolumn{2}{c}{Mean wait$\downarrow$} \\
\cmidrule(lr){2-3}\cmidrule(l){4-5}
Model & 300\,ms & 600\,ms & 5\% & 10\% \\
\midrule
LiveKit v1 & 9.9\% & 4.5\% & 543\,ms & 295\,ms \\
turn-1 (2.8B) & 10.6\% & 4.5\% & 553\,ms & 322\,ms \\
VoxTurn v1 (0.8B) & 11.5\% & 6.0\% & 669\,ms & 335\,ms \\
\midrule
\textbf{\method} & \textbf{6.8}\% & \textbf{3.4}\% & \textbf{390}\,ms & \textbf{241}\,ms \\
\quad - w/o dialogue history & 10.4\% & 4.7\% & 562\,ms & 327\,ms \\
\bottomrule
\end{tabular*}
\end{table}

\paragraph{Whether \method{} retains duplex audio capabilities?}
The added complexity of video processing could degrade the original audio performance.
Yet, as shown in~\cref{tab:avduplex}, \method{} achieves a speech ISR of 83.8\% on AV-DuplexBench.
To further assess how well \method{} reasons about spoken questions, we evaluate it on Big Bench Audio.
As shown in~\cref{tab:spoken}, \method{} achieves 96.6\% accuracy across 1,000 questions, 0.8 percentage points above the score reported for GPT-Realtime-2.1.
Together, these results show that \method{} remains responsive to spoken interruptions while answering spoken questions accurately.

\paragraph{How well does \method{} detect the end of a user's turn?}
We evaluate $\theta_A$ on 1,250 pauses from eot-bench to test whether it can distinguish a brief pause from the end of a user's turn.
According to~\cref{tab:eot}, at a mean wait of 300\,ms, \method{} achieves a cut-off rate of 6.8\%, compared with 9.9\% for the strongest baseline.
At a fixed cut-off rate of 5\%, \method{} waits 390\,ms on average, 153\,ms less than LiveKit v1.
Overall, \method{} responds sooner and cuts users off less often, ensuring smoother turn-taking in full-duplex conversations.

\section{Conclusion}

In this work, we present \method{}, a modular system for multimodal full-duplex interaction that separates semantic reasoning from continuous audio-visual turn-taking.
The central VLM translates spoken requests into visual guidance, allowing the visual turn-taking module to initiate or interrupt a reply when the relevant event occurs later in the conversation.
With a locally hosted Qwen3.8-27B, \method{} scores 70.4 on AV-DuplexBench, outperforming GPT-Realtime-2.1 by 17.7 points.
It also achieves the highest visual interruption success rate among the evaluated systems at 57.1\%.
Together, these results show that \method{} can time its responses to visual cues during an ongoing conversation, highlighting its potential to interact naturally with users in everyday life.

\bibliography{references}
\bibliographystyle{icml2026}

\clearpage
\appendix
\onecolumn
\section{Evaluation Protocols}

\paragraph{System settings.}
We use Claude Opus~5 for all full-system evaluations outside AV-DuplexBench.
With a hosted VLM, four NVIDIA H200 GPUs serve eight concurrent sessions.
We use a fifth H200 to run Qwen3.8-27B locally.

\paragraph{AV-DuplexBench.}
We evaluated 845 real-time replays with the official scorer.
We ran GPT-Realtime-2.1 with default turn detection at 1 fps and Freefall with Opus 5.
Other baselines come from the benchmark paper.
For~\cref{tab:avduplex}, the benchmark combines scores for changing and maintaining behavior using the harmonic mean within each group.

\paragraph{OmniInteract.}
We use GPT-5.6-sol on 250 videos for judgement.
OmniInteract penalizes late and unsolicited speech.
Real-time, proactive and nested questions are subsets of Single. NCCS is the geometric mean of inner and outer answer correctness, scaled by 100.

\paragraph{Omni-StreamingEval.}
We evaluate \method{} and MiniCPM-o~4.5 on all 360 Proactive Reminder samples using the \href{https://github.com/OpenBMB/Omni-DuplexEval/blob/962cec448ac37a377ffb963b476778777d11d346/proactive_reminder.py}{released scoring script} with GPT-5.6-sol as the judge.
For event reminders (128 samples) and post-event reminders (99 samples), a sample succeeds only if the system gives a correct reminder within 10\,s of every target occurrence.
For corrections (133 samples), the judge checks the full response for a correction of the false premise without imposing a time window.
We average the three task success rates with equal weight.

\paragraph{Big Bench Audio.}
Following \citet{bbaprotocol}, we transcribe spoken answers and use an LLM to judge their correctness against the reference answers.
For \method{}, we use Whisper large-v2~\cite{whisper} for transcription and GLM 5.3 Flash as the judge.
We evaluated MiniCPM-o~4.5 with SGLang-Omni and took the remaining baseline scores from \href{https://artificialanalysis.ai/speech-to-speech/}{Artificial Analysis}.

\paragraph{End-of-turn detection.}
We evaluate 1,250 pauses from the English validation set of eot-bench.
A cut-off occurs when the model treats a pause as the end of the user's turn.
\method{} uses the audio from the current turn and the text of earlier user and assistant turns.
For the ablation, we remove only the text of earlier turns. Baselines come from VoxTurn~\cite{voxturn}.

\paragraph{Gesture trials.}
We replay the same 50 videos under four spoken instructions for each setting in~\cref{tab:frames}.
Each video shows HaGRID images of one to five raised fingers in random order, with 3\,s per image and a 1\,s neutral interval between images.
In direct and reasoning trials, the assistant must reply when the target count appears. The user either states the count or asks the assistant to infer it from a sum.
In interruption trials, the assistant must stop telling a story when the target appears. In control trials, it must say \emph{ready} and remain silent.
A reply or stop succeeds only if the first action matches the request and occurs between 0.6\,s after target onset and 1\,s after target offset.
Any reply after \emph{ready} counts as a false response.
We score interruptions only if playback is active at target onset.

\paragraph{Visual stop latency.}
On AV-DuplexBench, we measure time from cue onset to the end of the interrupted answer, counting stops within the official five-second window.
We report the remeasured median for \method{}.
For \cref{tab:latency}, we rescore the 115 original GPT-Realtime-2.1 recordings using the official evaluator, Parakeet-TDT-0.6B-v2 and GPT-5.6-sol via the OpenAI API.

\clearpage
\section{Token Usage and Cost}

\subsection{Token Usage}

\begin{table}[!ht]
\centering
\caption{\textbf{API tokens and relative cost at a common token price.}
Cost is relative to GPT-Realtime-2.1 within each row.}
\label{tab:tokens}
\small
\begin{tabular*}{\linewidth}{@{\extracolsep{\fill}}llrrr@{}}
\toprule
Benchmark & Unit & \method{} & GPT-Realtime-2.1 & Relative cost \\
\midrule
AV-DuplexBench & Tokens per hour & 0.26M & 0.50M & 51.7\% \\
OmniInteract & Tokens per 250 videos & 4.84M & 42.26M & 11.5\% \\
\bottomrule
\end{tabular*}
\end{table}

As shown in~\cref{tab:tokens}, \method{} uses 51.7\% of GPT-Realtime-2.1's hourly API token count on AV-DuplexBench.
Across 250 OmniInteract videos, \method{} uses about 4.84M API tokens, just \textbf{11.5\%} of the 42.26M recorded for GPT-Realtime-2.1.
At a common price per token, these percentages also represent relative API costs.

\subsection{Pricing}

\begin{table}[!ht]
\centering
\caption{\textbf{Total API cost by benchmark (USD).}
Costs exclude local computation.}
\label{tab:costbench}
\small
\begin{tabular*}{\linewidth}{@{\extracolsep{\fill}}lccc@{}}
\toprule
System & AV-DuplexBench & VideoFDB & Omni-StreamingEval \\
\midrule
GPT-Realtime-2.1 & 76.66 & 15.41 & 24.84 \\
MOSS-Live & 71.15 & 4.83 & 23.00 \\
\midrule
\textbf{\method} & 38.43 & 8.66 & 12.42 \\
\bottomrule
\end{tabular*}
\end{table}

As shown in~\cref{tab:costbench}, \method{} incurs around 55\% of GPT-Realtime-2.1's API cost.
\method{} costs the least on AV-DuplexBench and Omni-StreamingEval, while MOSS-Live costs the least on VideoFDB.

\end{document}